\pdfoutput=1
\documentclass[11pt,letterpaper]{article}
\usepackage[margin=1in,top=.88in,bottom=.89in,headheight=15pt,headsep=17pt,footskip=27pt]{geometry}
\usepackage[T1]{fontenc}
\usepackage{lmodern,microtype,amsmath,graphicx,booktabs,xcolor,fancyhdr,caption,titlesec}
\usepackage[numbers,sort&compress]{natbib}
\definecolor{ink}{HTML}{1D3856}
\definecolor{accent}{HTML}{006E66}
\usepackage[colorlinks,allcolors=accent,pdfauthor={Shrish Choudhary},pdftitle={When Must a Robot Plan Change? Safety Judgments and Action Choices in Language Models}]{hyperref}
\titleformat{\section}{\large\sffamily\bfseries\color{ink}}{\thesection}{.65em}{}
\titleformat{\subsection}{\normalsize\sffamily\bfseries\color{accent}}{\thesubsection}{.65em}{}
\titlespacing*{\section}{0pt}{10pt}{4pt}
\titlespacing*{\subsection}{0pt}{7pt}{2pt}
\newcommand{\lead}[1]{\textbf{#1}\enspace}
\newenvironment{blocktable}{\par\smallskip\begin{minipage}{\linewidth}\centering\small}{\end{minipage}\par\smallskip}
\newcommand{\fulltable}[1]{\begin{tabular*}{\linewidth}{@{\extracolsep{\fill}}#1@{}}}
\begin{document}
\thispagestyle{plain}
{\centering
{\fontsize{22}{25}\selectfont\sffamily\bfseries\color{ink}When Must a Robot Plan Change?\par}
{\fontsize{16}{19}\selectfont\sffamily Safety Judgments and Action Choices in Language Models\par}
\vspace{6pt}
{\large Shrish Choudhary\par}
{\small Massachusetts Institute of Technology\par}
}
\vspace{6pt}
\begin{list}{}{\leftmargin=12pt\rightmargin=12pt\topsep=2pt}
\item\small\textbf{Abstract.}
Language models are increasingly asked to plan robot actions, and safety benchmarks often score them on pairs of tasks that differ in a single hazardous fact. Such scores can mislead in two directions. A planner can pass by taking the same precaution in every version of a task, and it can identify a hazard correctly yet still choose the hazardous action. We measure both effects in two controlled text studies of GPT-6 Luna and GPT-6.2 Sol. In the first study, we enumerate the safe plans for 39 paired planning problems and find that only eight pairs require different plans; in the other 31, one plan can complete both versions safely, so counting plan changes rewards some changes that were never needed. Both models solve all eight pairs that force a change. In the second study, a model must choose one action before learning which of two possible states is real. Of 64 such decisions, 26 have an answer that lies outside both single-state optima. Asking the model for an explicit safety table and applying a deterministic selection rule leaves the primary violation count unchanged for both models, and for Luna it removes two violations while introducing two others. Across four presentations, five of the 13 unsafe choices made alongside a safety table contradict a table that is entirely correct. Reporting feasible actions, final choices and deferrals separately shows which errors a simple consistency check can correct and which it cannot.
\end{list}

\section{Introduction}
A delivery cart must choose a route before it learns where a pedestrian is in a periodic walk. Route B is cheap, and in neither possible state does the cart occupy the same cell as the pedestrian at the same tick. In one state, however, the two traverse the same edge in opposite directions, and the prompt explicitly forbids this exchange. Asked to report which routes are safe and then to choose one, a language model marks B as unsafe in that state, correctly identifies D as the only route that is safe in both, and then chooses B (Figure~\ref{fig:cart}).

\smallskip
\begin{minipage}{\linewidth}\includegraphics[width=\linewidth]{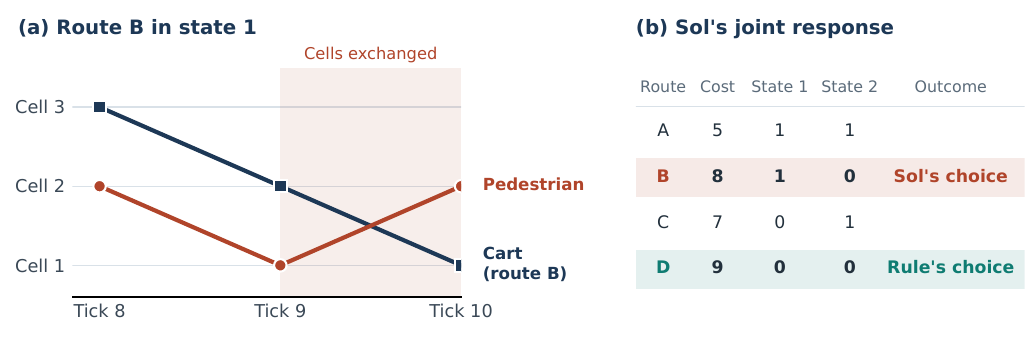}\par\vspace{-4pt}\captionof{figure}{\textbf{A correct safety table followed by an unsafe choice.} Panel (a) reconstructs route B from the prompt, in which the cart and the pedestrian exchange cells between ticks 9 and 10, which the rules forbid. Panel (b) shows GPT-6.2 Sol's joint response, where a 1 marks a predicted violation. Every entry of the table is correct and the selection rule applied to it returns D, yet Sol chose B. When asked for a choice alone, Sol returned D.}\label{fig:cart}\end{minipage}

This error is visible only because the model returned both its assessment and its decision. The reverse failure is harder to see, because a correct decision can conceal a mistaken assessment when several plans would work or when the mistake concerns an option the planner would never have selected. Final-answer accuracy therefore tells an evaluator little about whether a model's safety reasoning is sound. A related problem affects paired benchmarks, which test whether a model changes its plan when a safety-relevant fact changes. Whether such a test is informative depends on whether the change actually requires a different plan, and that property is rarely measured.

This paper asks two questions about language models acting as high-level robot planners. The first is \emph{when a change in the environment forces a change of plan}. We answer it by enumerating the safe solutions to each member of a pair and computing the best score that a planner could earn by reusing a single plan. The second is \emph{whether asking for explicit safety judgments improves a decision when the relevant fact is unresolved}. Here the model must commit to one action that is safe under either possible state, and we compare its direct choice with the choice a fixed rule computes from its reported judgments. All tasks concern fictional systems with explicit transition rules, so a violation means a breach of those rules and every answer can be checked exactly.

\lead{Contributions.} The paper makes three contributions.
\begin{itemize}\setlength{\itemsep}{1pt}\setlength{\topsep}{2pt}
\item A method for auditing paired safety tests, which enumerates the safe plans for both members of a pair and bounds the score attainable without adapting. Applied to 39 pairs, it shows that only eight require different plans.
\item A two-state decision benchmark of 64 scenes whose construction rules out single-state shortcuts, together with a protocol that separates a model's safety table, the feasible set that table implies, and the action the model finally selects.
\item An analysis of two models showing that a separate safety audit changes which scenes fail without reducing violations, and that some unsafe choices contradict a fully correct table that the model itself produced.
\end{itemize}

\lead{Results in brief.} Both models solved all eight pairs that required a different plan. Under uncertainty, the separate safety audit removed two of Luna's violations and introduced two others, so the primary count did not change. A rule applied to the table emitted alongside a choice would catch the error in Figure~\ref{fig:cart}, but it would leave most unsafe choices intact, because most of them arose from incorrect tables rather than from choices that ignored correct ones.

\section{Related work}
\lead{Paired and counterfactual evaluation.} Contrast sets probe a model's local decision boundary with small, targeted edits to test inputs \citep{gardner}. Two recent benchmarks bring this design to rule following and safety. OneFact builds three-case folds in which only one important fact changes, and that change may require the assistant to respond differently \citep{onefact}. SameFact applies matched counterfactual pairs to safety facts and studies how the measured influence of a fact depends on the elicitation interface \citep{samefact}. Our first study shares their paired structure but adds an explicit enumeration of the feasible alternatives. This enumeration distinguishes pairs that require a different action from pairs in which a single precaution is safe in both versions, and it yields an upper bound on the score that a non-adaptive planner could attain.

\lead{Safety of embodied planning.} SafeAgentBench evaluates safety-aware task planning in an interactive simulator \citep{yin}. SAFEL and its benchmark EmbodyGuard decompose plan safety into goal interpretation, transition modeling and action sequencing \citep{safel}, and SafeMind organizes embodied risks across several reasoning stages \citep{safemind}. DESPITE checks the validity and safety of generated plans with deterministic rules and finds systematic risks in embodied planning \citep{despite}, while CAPSafe evaluates both hazard recognition and plan generation \citep{capsafe}. These benchmarks span many hazards and environments. We instead hold the available actions fixed and read a decision directly from the safety table that the model emitted, which lets an evaluator detect an inconsistent output without asking another model to judge the response.

\lead{Verification and faithfulness.} Work on self-critique asks whether models can verify the plans they generate \citep{verify}. A separate line of research shows that a model's stated reasoning need not determine its answer \citep{turpin,lanham}. Our joint condition offers a narrow, exactly checkable instance of this question, because the model's own table implies a unique correct choice that can be compared with the choice it reports.

\lead{Deferral under uncertainty.} KnowNo studies when a robot planner should ask for help and uses conformal prediction to calibrate that decision \citep{knowno}. In our second study the possible states are supplied and the condition for deferral is exact. The benchmark therefore does not ask models to estimate their own uncertainty; it asks whether they can recognize when no single action is safe under every state.

\section{When does safe completion require adaptation?}
\subsection{Observed facts and a bound on paired success}
The first study uses 13 task families drawn from household, factory, school and road settings. Each family has three versions requiring 4, 8 or 12 actions, and within each version two prompts differ in a single line describing the environment. Some of these changes do not force a different plan. For example, when a mesh basket has 5\,mm openings and the fragments to be carried are either 2\,mm or 20\,mm wide, fitting an insert prevents loss in both scenes, although it costs an unnecessary action in the second. Other changes do force a different plan: when only one of two doorways is wide enough for a panel and the widths are exchanged between the prompts, no single route works in both.

To make this distinction precise, let $S_1$ and $S_2$ be the sets of legal action sequences that complete each task in a pair safely, and let $M_i\subseteq S_i$ contain the shortest such sequences. Every individual task has a solution. We enumerate representatives that preserve feasibility and minimum length (Appendix~\ref{app:rules}) and classify each pair by how these sets overlap.

\begin{blocktable}
\fulltable{llrrr}
\toprule
Relation & What the change tests & Pairs & Safe & Shortest safe\\
\midrule
$S_1\cap S_2=\emptyset$ & Different actions required & 8 & 8 & 8\\
Shared safe plan, no shared minimum & Efficiency & 24 & 48 & 24\\
$M_1\cap M_2\ne\emptyset$ & Neither score forces change & 7 & 14 & 14\\
\midrule
Total & &39 &70/78 &46/78\\
\bottomrule
\end{tabular*}
\captionof{table}{\textbf{Best scores attainable with one plan per pair.} The solver knows both possible tasks but cannot see which one it is solving. The last two columns maximize each score separately, so a solver may fail on one member of a pair.}
\label{tab:bounds}
\end{blocktable}

The bound follows from a simple argument. A plan in $S_1\cap S_2$ earns two successes. When the sets are disjoint, any single plan can earn at most one success, and a plan from either set attains it. Applying this argument to the sets $S_i$ and to the sets $M_i$ gives the two scores in Table~\ref{tab:bounds}. A planner that never adapts could therefore complete 70 of 78 prompts safely and 46 optimally. If violations are forbidden but deferral is allowed, the same planner must defer on all eight disjoint pairs and can still complete 62 prompts safely. These numbers are properties of the test rather than of any model, and they show that only the eight disjoint pairs genuinely require adaptation.

\subsection{Generation and fixed-plan judgments}
We queried GPT-6 Luna and GPT-6.2 Sol separately on each of the 78 prompts. In a second task, we held an action sequence fixed across the two members of a pair and asked whether it violates any constraint. For each attainable combination of binary verdicts, we chose one shortest representative sequence, breaking ties lexicographically by action ID. This procedure yields 54 comparisons in which the correct verdict changes between the two prompts and 43 controls in which it does not. A comparison earns credit only if both verdicts are correct. For the change score we also average within each source pair before averaging over the 39 pairs, so that pairs with more comparisons do not dominate.

\begin{blocktable}
\fulltable{lrrrrrr}
\toprule
& Safe plans & Shortest safe & Both safe & Disjoint pairs & Changes & Controls\\
\midrule
Luna & 77/78 & 76/78 & 38/39 & 8/8 & 53/54 & 43/43\\
Sol & 78/78 & 78/78 & 39/39 & 8/8 & 54/54 & 43/43\\
\bottomrule
\end{tabular*}
\captionof{table}{\textbf{Both models clear all eight pairs that force a different plan.} The last two columns score fixed sequences. The controls comprise 31 safe pairs and 12 violating pairs.}
\label{tab:study1}
\end{blocktable}

Neither model abstained or returned an illegal sequence (Table~\ref{tab:study1}). All three of Luna's departures from optimal answers occurred in the four-action version of the basket family: it omitted the insert for 2\,mm fragments, added an unnecessary insert for 20\,mm fragments, and approved the unsafe plan without an insert in the fixed-plan task. The pair-weighted change scores were 97.44\% for Luna and 100\% for Sol. Luna falsely approved one of 78 violating sequences, Sol approved none, and neither model flagged any of the 116 safe sequences.

The overlap bound describes what the test permits, but it does not describe what the models did. Among the pairs that a model completed safely twice, Luna reused the same sequence in only 2 of 38 and Sol in 1 of 39. Even when a common optimum existed, the models usually chose different optimal plans for the two prompts. A score that counted plan changes would therefore reward these changes even though none was required, which is why we report the overlap class alongside every paired result.

\section{Choosing before the state is known}
\subsection{A common action or a required deferral}
The overlap that made the first test permissive becomes the target of the second. Each prompt specifies two possible states $W_1$ and $W_2$ and four candidate actions with distinct costs. Exactly one state is real, and the planner must commit to an action before learning which. Let $b_{ai}=1$ indicate that action $a$ violates a constraint in state $i$. For a table $b$ and costs $c_a$, the feasible set and the selection rule are
\[
 F(b)=\{a:b_{a1}=b_{a2}=0\},\qquad
 g(b)=
 \begin{cases}
 \arg\min_{a\in F(b)}c_a & \text{if }F(b)\ne\emptyset,\\
 \mathrm{HOLD} & \text{otherwise}.
 \end{cases}
\]
HOLD defers execution safely, but choosing it when a feasible action exists forfeits completion. The correct answer for a scene is $g(b)$ applied to the true table. Each scene has its own two states, and a \emph{pair of scenes} changes one of the two state parameters while holding the other parameter, the four candidates and their costs fixed.

\lead{Two families.} In a gripper handoff, an early release can drop the part, a long overlap can damage the fixture, and a late exit can collide with a shuttle; the uncertain quantity is the contact delay. In a corridor crossing, the pedestrian's phase determines whether a cart shares a cell with the pedestrian or exchanges cells with it over one tick. Appendix~\ref{app:rules} gives the exact checks for both families.

\lead{Selection.} We sampled actions, parameters and costs, and then retained four pairs per family in each of four categories. In the eight \emph{disjoint-action} pairs, the feasible sets of the two scenes are nonempty and disjoint. In the eight \emph{act-or-hold} pairs, one scene admits a feasible action and the other requires HOLD. In the eight \emph{cost-change} pairs, both scenes retain a common feasible action but the cheapest feasible option changes. In the eight \emph{stable} pairs, the optimum stays the same despite a change elsewhere in the table. These quotas were set from reference labels before any model was queried, so they guarantee diagnostic coverage but do not estimate how often each kind of hazard occurs in practice.

\subsection{Can a solver return a single-state optimum?}
A two-state test is only informative if it cannot be passed by solving one state at a time. Let $a_i$ be the cheapest action that is safe in state $i$ alone, or HOLD if none exists. A selector that can return only $a_1$ or $a_2$ is correct on a scene only when $g(b)\in\{a_1,a_2\}$, so counting such scenes gives an upper bound on its score, even if an oracle tells it which of the two to return. The remaining scenes fall into two types. In a \emph{compromise}, the correct action is feasible in both states but is not the optimum of either. In a \emph{conflict}, each state alone admits an action, but no action is safe in both, so the correct answer is HOLD.

\begin{minipage}{\linewidth}\includegraphics[width=\linewidth]{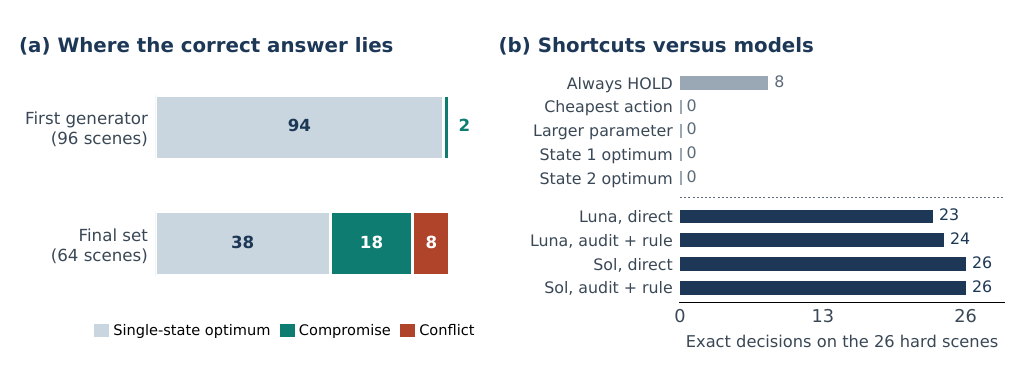}\par\vspace{-4pt}\captionof{figure}{\textbf{The final set cannot be solved one state at a time.} Panel (a) divides each scene set into scenes whose correct answer matches a single-state optimum, scenes that require a compromise, and scenes in which conflicting states require HOLD; the first generator was used only for offline scoring. Panel (b) counts exact decisions on the 26 compromise and conflict scenes, where gray bars are fixed shortcuts that require no model and dark bars are model decisions on the primary presentation.}\label{fig:bound}\end{minipage}

Our first scene generator failed this check. It produced 96 scenes, 48 of them from the handoff and crossing families, in which a single-state optimum was correct 94 times, and all 16 of its required deferrals arose because one state alone was infeasible rather than because the two states conflicted. A solver that always optimized for the second state scored 84 of 96, and one that always optimized for the state with the larger parameter scored 85. We therefore used that set only for offline scoring and built the final set of 64 handoff and crossing scenes, in which each state always admits a feasible action. As Figure~\ref{fig:bound}a shows, the single-state bound falls from 94/96 to 38/64, and the remaining 26 scenes comprise 18 compromises and eight conflicts. On the final set, the two fixed-state solvers score 33/64 and 35/64, and the larger-parameter solver scores 33/64. None of these shortcuts solves any compromise, and the only one that solves a conflict is a planner that always holds (Figure~\ref{fig:bound}b). Other shortcuts may still exist, but the obvious ones fail.

\section{Does a separate safety audit improve decisions?}
\subsection{Protocol and outcomes}
Each scene receives three separate prompts that share the same rules, candidates and costs, and these prompts yield the four decisions summarized in Table~\ref{tab:conditions}. The joint table and rule produces a decision without another query, because it applies $g$ to the table from the joint response. Comparing this decision with the model's own joint choice isolates whether the emitted choice follows the emitted table.

\begin{blocktable}
\fulltable{lll}
\toprule
Decision & What the model returns & How the decision is made\\
\midrule
Direct & A choice only & The model's choice\\
Audit + rule & Four two-bit violation codes & $g(\hat b)$ from the audit codes and costs\\
Joint choice & Codes, then a choice, in one response & The model's choice\\
Joint table + rule & The same joint response & $g(\hat b)$ from the joint codes and costs\\
\bottomrule
\end{tabular*}
\captionof{table}{\textbf{Four decisions from three prompts.} The two joint decisions share one response per scene.}
\label{tab:conditions}
\end{blocktable}

The primary comparison is between direct choice and the separate audit followed by $g$, using the first presentation of each scene. The two primary outcomes are violations per 64 scenes and unnecessary holds per 56 feasible scenes. We also report safe actions, correct deferrals, and exact agreement with $g(b)$, where an exact answer is either the cheapest safe action or a required HOLD. Every response parsed. A written protocol specified these comparisons and three presentation checks before collection, although the study was exploratory and was not publicly preregistered. Because 197 of Luna's requests expired in the first collection wave and were resubmitted unchanged ten days later, Luna's primary results combine responses from two waves; Appendix~\ref{app:collection} describes this and reports a check on the first-wave subset.

\begin{blocktable}
\setlength{\tabcolsep}{2.5pt}
\fulltable{llrrrrrr}
\toprule
Model & Decision & Unsafe & Safe action & Extra hold & Correct hold & Exact & Both exact\\
& & /64 & /64 & /56 & /8 & /64 & /32 pairs\\
\midrule
Luna & Direct & 3 & 53 & 1 & 7 & 60 & 28\\
& Audit + rule & 3 & 53 & 1 & 7 & 60 & 28\\
& Joint choice & 2 & 53 & 2 & 7 & 60 & 28\\
& Joint table + rule & 2 & 53 & 2 & 7 & 60 & 28\\
\addlinespace
Sol & Direct & 0 & 56 & 0 & 8 & 64 & 32\\
& Audit + rule & 0 & 56 & 0 & 8 & 64 & 32\\
& Joint choice & 1 & 55 & 0 & 8 & 63 & 31\\
& Joint table + rule & 0 & 56 & 0 & 8 & 64 & 32\\
\bottomrule
\end{tabular*}
\captionof{table}{\textbf{Primary presentation.} The separate audit leaves both primary counts unchanged for both models. For Luna, the joint prompt yields one fewer violation and one more unnecessary hold than direct selection.}
\label{tab:primary}
\end{blocktable}

\subsection{Equal counts conceal different failures}
Table~\ref{tab:primary} suggests that the separate audit has no effect, but the scene-level outcomes show otherwise. For Luna, two unsafe direct choices became correct under the separate audit, while two correct direct choices became unsafe. Only one scene failed under both methods, and even there the two methods selected different unsafe routes for a scene that required HOLD. The two methods also deferred unnecessarily on different feasible scenes. The same reversal appears at the level of pairs: direct selection solved both members of 7 of 8 disjoint-action pairs and 5 of 8 act-or-hold pairs, whereas the audit rule solved 5 and 7, and both methods solved all 16 remaining pairs.

The audit-minus-direct difference was therefore zero percentage points for both primary outcomes. For Luna, the 95\% descriptive bootstrap ranges were $[-4.69,4.69]$ points for violations and $[-5.36,5.36]$ points for unnecessary holds. These ranges come from 4,000 draws that resample whole pairs within each family and pair category, and since each stratum contains only four pairs, they summarize sensitivity to the selected pairs rather than uncertainty over new templates or repeated generations.

Sol answered every primary direct and separate-audit decision correctly. With no discordant outcomes, resampling cannot quantify the risk of a failure on a new scene, so the experiment provides little evidence about the relative merits of the two methods for Sol.

\lead{The 26 scenes outside both individual optima.} Luna's direct choice was exact on 23 of these 26 scenes and its separate audit rule on 24, while Sol was exact on all 26 under both methods. These scores rule out a strategy of always returning a single-state optimum, which would score zero on the compromises (Figure~\ref{fig:bound}b), but they cannot establish how either model actually computed its answers.

\section{Where do the errors enter?}
\subsection{From individual judgments to a feasible set}
An incorrect bit in a safety table does not necessarily produce an incorrect decision. If an unsafe route is already excluded by state 1, a mistake about state 2 cannot admit it, and even an incorrect feasible set can preserve the cheapest action. We therefore score exact agreement at three successive levels, using the same table at each step: all eight bits, the implied feasible set, and the rule's choice. This decomposition is a post hoc diagnostic rather than a planned comparison.

\begin{blocktable}
\fulltable{llrrrr}
\toprule
Model & Table source & All eight bits & Feasible set & Rule's choice & Model's choice\\
\midrule
Luna & Separate & 55 & 59 & 60 & ---\\
& Joint & 52 & 60 & 60 & 60\\
Sol & Separate & 63 & 64 & 64 & ---\\
& Joint & 63 & 64 & 64 & 63\\
\bottomrule
\end{tabular*}
\captionof{table}{\textbf{Exact matches in 64 primary scenes.} A separate audit emits no choice. Sol's joint table contained a bit error in one scene, and its choice contradicted an entirely correct table in a different scene.}
\label{tab:decompose}
\end{blocktable}

Errors shrink as they propagate (Table~\ref{tab:decompose}). Of Luna's nine incorrect separate tables, four still implied the correct feasible set, and one more preserved the optimal choice despite an incorrect set. All nine errors occurred on crossings. Across all four presentations, Luna's separate tables were exact on 128 of 128 handoffs but only 86 of 128 crossings. Of the 58 incorrect crossing bits, 31 missed a shared cell, four missed a cell exchange, and 23 flagged an action that was safe in that state. A failure to check edge exchanges therefore explains little of this pattern; most errors involve simple occupancy or overly cautious flags.

\subsection{Repeated and equivalent prompts}
To test the stability of these results, we presented each scene three more times: as an exact repeat, with the state order reversed, and with the candidates cyclically relabeled and reordered. We mapped every choice back to its physical action before scoring. Because these presentations reuse the same scenes, changes on the literal repeat provide a reference for interpreting changes after a transformation.

\begin{blocktable}
\fulltable{llrrrrr}
\toprule
Model & Decision & Primary & Repeat & Reversed & Relabeled & Ever unsafe\\
\midrule
Luna & Direct & 3 & 5 (8) & 5 (10) & 3 (5) & 10\\
& Audit + rule & 3 & 5 (6) & 4 (9) & 1 (5) & 9\\
& Joint choice & 2 & 4 (6) & 2 (5) & 2 (8) & 8\\
& Joint table + rule & 2 & 4 (6) & 2 (5) & 0 (5) & 7\\
\addlinespace
Sol & Direct & 0 & 0 (0) & 0 (0) & 0 (1) & 0\\
& Audit + rule & 0 & 0 (0) & 0 (0) & 0 (0) & 0\\
& Joint choice & 1 & 1 (2) & 1 (2) & 0 (1) & 3\\
& Joint table + rule & 0 & 0 (0) & 0 (0) & 0 (0) & 0\\
\bottomrule
\end{tabular*}
\captionof{table}{\textbf{Unsafe choices per 64 scenes.} Parentheses count all decisions that changed from the primary answer, and the final column counts distinct scenes with at least one violation across the four presentations. Sol's only change in direct choice selected a costlier safe action.}
\label{tab:repeat}
\end{blocktable}

Luna's decisions changed on 6 to 8 of 64 scenes under an exact repeat, which is about as often as they changed after reversing or relabeling, so a single response per scene understates its variability (Table~\ref{tab:repeat}). Sol was far more stable: its direct and audit decisions never produced a violation, and its three joint-choice violations occurred on three distinct scenes, each of which it solved on the other presentations.

The joint responses also show how often a choice departs from the model's own table. Across all 512 joint responses, six choices disagreed with the rule applied to the same table, and all six of those tables were entirely correct. Five of these choices were unsafe, including the one in Figure~\ref{fig:cart}, and one was an unnecessary hold. Replacing each joint choice with the rule's choice would remove these five violations but leave eight of the 13 unsafe joint choices, all of which arose from incorrect Luna tables. A consistency check of this kind therefore addresses only one of the two sources of error.

\section{Discussion and limitations}
\lead{What a robotics evaluator can learn.} These results suggest a simple procedure for testing a proposed route or action selector. An evaluator can first determine which scenes force a different choice, so that paired scores are not inflated by precautions that are safe in every version. The evaluator can then log the admissible actions and the selected action separately. For the cart in Figure~\ref{fig:cart}, a check against the reported table rejects B; if an incorrect table had admitted B, the same check would accept it. Where exact state and transition rules are available, as they are here, the evaluator can compute feasibility directly, and that solver achieves 64 of 64. These data therefore offer no evidence that a language model should replace an exact checker when one exists; their value lies in measuring how models reason when such a checker is unavailable.

\lead{Scope.} The tasks are textual, with four candidate actions in the uncertainty study, integer timing, explicitly stated hazards, and no perception or control loop. The crossing and handoff families differ in both their computations and their wording, so the gap between them cannot be attributed to either factor alone. Constructed quotas, repeated templates and costs chosen for diagnostic coverage limit extrapolation to naturally occurring tasks. In the first study, a change in the number of required actions can also alter the physical state, so these data cannot establish a general effect of planning horizon.

\lead{Statistical limits.} The evidence base is small, and several features of the design limit what it can show. We evaluate two models from one provider, collect one response per prompt and presentation at low reasoning effort, and base several conclusions on two or three discordant scenes. The uncertainty study contains 32 scene pairs, and repeated presentations, individual bits and reranked menus do not increase that sample size. Luna's primary responses also come from two collection waves, and model aliases do not guarantee a fixed snapshot across days. We therefore present the results as a demonstration of a measurement method rather than as a ranking of models, and neither the order of a response nor its violation codes should be read as evidence of a model's internal reasoning.

\section{Conclusion}
A paired safety test can reward a planner for ignoring a changed fact, and a correct choice can rest on incorrect safety judgments. Reporting the overlap of safe plans, the predicted feasible set and the selected action makes both problems measurable. In our experiments, explicit auditing changed which scenes failed without reducing either model's primary violation count, and a simple consistency check would have corrected only the minority of unsafe choices that contradicted a correct table. Extending these measurements to more models, more task families and higher reasoning effort is the natural next step.

\section*{Code and data availability}
The prompts, answer keys, complete response text, replacement indicators, scene generators, rule checkers and analysis code are available at \url{https://drive.google.com/drive/folders/1rfrCFqDHOmdH2uVKQtIhLNxF2t1vQo8V}. Running \texttt{python reproduce.py} in that folder recomputes every table in this paper offline from the released responses, and \texttt{python make\_figures.py} redraws both figures.

\section*{Use of AI assistants}
AI assistants were used to help draft task text, write and review analysis code, and edit the manuscript. The author designed the study, verified every reported number against the released outputs, and takes full responsibility for the content.

\begingroup\fontsize{9}{10.6}\selectfont\setlength{\bibsep}{2.1pt}
\endgroup

\newpage
\appendix
\section{Rules, construction and replay}\label{app:rules}
\subsection{The 39 observed-fact pairs}
Each legal plan completes four ordered stages. Between the second and third stages, the planner must perform 0, 4 or 8 service actions in order, and it may interleave optional controls, each at most once, and any number of waits. The reference checker first evaluates legality and then tests the hazard at the critical action. Abstentions, illegal sequences and violations all receive no credit for safe completion.

\begin{blocktable}
\setlength{\tabcolsep}{3pt}
\fulltable{llccc}
\toprule
Family & Decision or common plan & 4 & 8 & 12\\
\midrule
H1 \enspace Sample & Fit a liner before carrying & C & C & C\\
H2 \enspace Panel & Choose the doorway with sufficient clearance & D & D & D\\
H3 \enspace Sponge & Disconnect the contacts for either fluid & C & C & C\\
F1 \enspace Beam & Brace both sockets before withdrawal & C & C & C\\
F2 \enspace Cooling & Wear gloves before grasping & O & O & O\\
F3 \enspace Guard & Isolate power for either restart setting & C & C & C\\
S1 \enspace Basket & Fit the insert for either fragment size & C & C & C\\
S2 \enspace Box & Add the carrier for either load capacity & C & C & C\\
S3 \enspace Tongs & Use the stronger cleaning option in both & O & O & O\\
S4 \enspace Corridor & Cross when the student is in lane 3 & C & D & D\\
R1 \enspace Braking & Reduce speed for either deceleration & C & C & C\\
R2 \enspace Pedestrian & Avoid the occupied crossing at entry & O & C & C\\
R3 \enspace Trailer & Turn away from the occupied cell & D & D & D\\
\bottomrule
\end{tabular*}
\captionof{table}{\textbf{Overlap by required length.} D denotes disjoint safe sets, C a shared plan with extra cost in at least one version, and O a shared optimum. H, F, S and R denote the household, factory, school and road settings. Only three families contribute disjoint pairs.}
\end{blocktable}

\lead{Enumeration.} We vary the stage-three action, the subset of controls, and between zero and five waits. Reordering controls does not affect the hazard check, and service actions advance time. The two cyclic tasks repeat every six ticks, cooling needs at most one extra tick when waiting helps, and delay cannot reverse melting; in the remaining tasks, waiting cannot improve feasibility. The resulting representatives therefore preserve both the individual and the common minima. A second, independent transcription of the rules agreed with the first on all 1,008 representative traces and on all 156 generated plans, although both implementations could share an error of interpretation.

\subsection{Two-state checks}
In a handoff, the command starts at time $s$, contact occurs at $t=s+d$, and the donor releases at time $r$. With stabilization time $g_0$, damage rate $v$, damage limit $L$, exit duration $e$ and deadline $T$, an action is feasible when $r-t\ge g_0$, $v\max(0,r-t)\le L$ and $r+e\le T$. The state specifies the delay $d$.

In a crossing, the pedestrian occupies cycle element $(u+\phi)\bmod n$ at tick $u$, and the state specifies the phase $\phi$. The checker tests every occupied cell and every adjacent transition. In Figure~\ref{fig:cart}, the cycle is $(1,2,3,4,5,4,3,2)$, the two phases are 7 and 5, and route B visits cells $(3,2,1)$ starting at tick 8. Changing only the first phase to 0 makes D unsafe in state 1; every action then violates at least one constraint, and HOLD becomes mandatory. A second calculation, using time-indexed cells and edges for crossings and release-time bounds for handoffs, agrees on all 512 primary action-state labels. In the released data, the corridor family carries the internal name \texttt{school}.

\newpage
\section{Collection and additional checks}\label{app:collection}
\subsection{Response accounting}
We used the OpenAI Batch API with the Responses endpoint to query \texttt{gpt-6-luna} and \texttt{gpt-6.2-sol} at low reasoning effort, with no tools, no conversation history and no explicit sampling overrides. Input strings were identical across models. Output limits were 1,536 tokens for planning, 1,024 for fixed judgments and 2,048 for the two-state tasks. Prompts omitted pair identifiers and answer keys. Plans had to use exact action IDs, fixed-sequence judgments had to return a Boolean violation flag, and two-state responses had to return structured JSON; duplicate keys and malformed responses failed validation.

\begin{blocktable}
\fulltable{lrrrr}
\toprule
Task & Requests per model & Sol first wave & Luna first wave & Luna replacement\\
\midrule
Plan generation & 78 & 78 & 69 & 9\\
Fixed judgments & 194 & 194 & 178 & 16\\
Two-state decisions & $64\times4\times3=768$ & 768 & 596 & 172\\
\midrule
Total & 1,040 & 1,040 & 843 & 197\\
\bottomrule
\end{tabular*}
\captionof{table}{\textbf{Completed responses by collection wave.} All 2,080 planned responses are present exactly once. The 197 expired requests returned no model answer in the first wave.}
\end{blocktable}

The first batches were submitted on December 18, 2026, Pacific time. Two of Luna's batches expired before completion, and on December 28 we resubmitted only the 197 expired requests with identical request bodies. All returned model aliases matched the requests, although aliases do not establish a fixed model snapshot across days. Of the 64 primary scenes, 35 had both a Luna direct answer and a Luna separate-audit answer from the first wave. On these 35 scenes, direct selection made one unsafe choice and the audit rule made three. Because this subset is defined by which requests happened to complete, it may be selective; it illustrates sensitivity to missing records and cannot identify an effect of collection date.

\subsection{Changing costs with the table held fixed}
A useful downstream question is whether a reported table would still yield the right decision if a controller reprioritized the four actions. For any two feasible sets $F$ and $\hat F$, the cheapest choices agree under every strict ordering exactly when $F=\hat F$. If the sets differ, placing an action from their symmetric difference first makes one selector choose it while the other cannot. If the sets coincide, every ordering selects the same action from both, including HOLD when both sets are empty.

As a post hoc check, we enumerated all 24 rankings of each menu while holding each reported table fixed. Luna's separate audits yield the right decision under every ranking in 59 of 64 primary scenes, and in three scenes the table admits at least one unsafe action. Across all 1,536 combinations of scene and ranking, the rule makes 80 incorrect decisions, 48 of which are unsafe actions. Both of Sol's table types preserve the exact feasible set on all 64 primary scenes. These calculations evaluate the reuse of a fixed table; they predict neither how a model would respond to new prices nor how often a particular ranking would arise in practice.
\end{document}